\documentclass[conference]{IEEEtran}
\IEEEoverridecommandlockouts
\usepackage{cite}
\usepackage{caption} 
\usepackage{amsmath,amssymb,amsfonts}
\usepackage{graphicx}
\usepackage{textcomp}
\usepackage{xcolor}
\usepackage{url}
\usepackage{booktabs}
\usepackage{float}
\usepackage{array}
\def\BibTeX{{\rm B\kern-.05em{\sc i\kern-.025em b}\kern-.08em
    T\kern-.1667em\lower.7ex\hbox{E}\kern-.125emX}}

\begin{document}

\title{Privacy-First Multi-Agent AI Powered Virtual Counselor for SBIRT: Integrating Large Avatar Models with Zero-Retention Architectures}
\author{%
  \IEEEauthorblockN{%
  Ruiheng Yu$^{\dagger}$,
  James H. Bray$^{\ddagger}$,
  Yunqi Liu$^{\S}$, 
  Xinyu Qin$^{\dagger}$,
  Lu Wang$^{\dagger,\P,*}$}
  
  \IEEEauthorblockA{$^{\dagger}$Department of Biomedical Engineering, University of Houston, USA\\
  \texttt{\{xqin5, ryu11\}@cougarnet.uh.edu, lwang71@central.uh.edu}}

  \IEEEauthorblockA{$^{\ddagger}$Behavioral and Social Sciences Department, University of Houston, USA
  \texttt{jhbray@central.uh.edu}}

  \IEEEauthorblockA{$^{\P}$Department of Health Systems \& Population Health Sciences, University of Houston, USA\\
  }

  \IEEEauthorblockA{$^{\S}$Department of Mechanical \& Industrial Engineering, University of Toronto, Canada
  \texttt{yunqi.liu@utoronto.ca}}

  \thanks{$^{*}$Corresponding author: Lu Wang (lwang71@central.uh.edu).}
}

\maketitle
\begin{figure*}[t]
\centering
\includegraphics[width=6in]{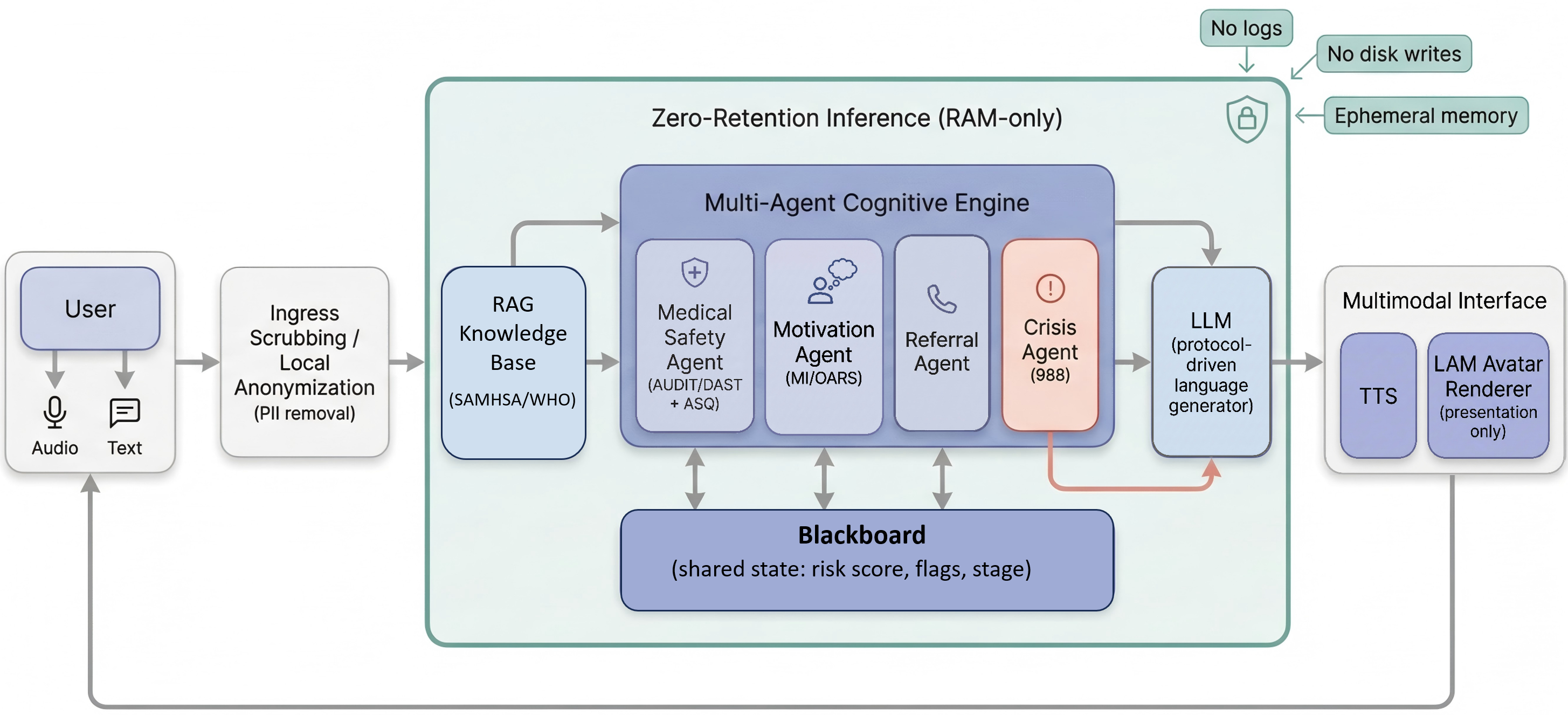}
\caption{System Architecture Diagram illustrating the interaction between the Multi-Agent Core, the Blackboard (shared state), and the Multimodal Avatar Interface. The Crisis Response Agent maintains override priority over all other agents.}
\label{fig:architecture}
\end{figure*}


\begin{abstract}
The Screening, Brief Intervention, and Referral to Treatment (SBIRT) framework is critical for early detection of substance use problems, yet its clinical adoption is impeded by resource constraints and patient reluctance to disclose sensitive behaviors. While Large Language Models (LLMs) offer conversational capabilities, their clinical deployment is limited by unreliable protocol adherence and privacy concerns. We introduce a Privacy-First Multi-Agent Virtual Counselor that operationalizes SBIRT by treating LLMs as protocol-driven generators governed by an explicit state machine, rather than autonomous decision-makers. Our blackboard-based architecture orchestrates specialized agents for screening such as AUDIT (Alcohol Use Disorders Identification Tests) and DAST (Drug Abuse Screening Test), motivational interviewing, and crisis response, achieving 97.2\% protocol accuracy and 98.8\% crisis detection recall on 500 simulated profiles. We address data security through a Hybrid Privacy Architecture combining server-side zero-retention design (RAM-only processing, no persistent storage on our infrastructure) with optional client-side encrypted state, supported by an explicit threat model and auditable engineering controls. To support therapeutic alliance, we integrate a Large Avatar Model providing synchronized non-verbal cues as a presentation layer. This work demonstrates an auditable architectural approach to protocol-constrained behavioral health interaction; clinical efficacy is reserved for future human-subjects studies.
\end{abstract}


\section{Introduction}

Substance use disorders represent a pervasive global health challenge, yet the gap between treatment need and availability remains substantial. The Screening, Brief Intervention, and Referral to Treatment (SBIRT) model addresses this gap by integrating early intervention into primary care and community settings ~\cite{babor2023screening}. By identifying individuals at moderate risk before they progress to dependence, SBIRT functions as a vital preventative measure. However, its practical translation into routine clinical workflows is often hampered by the scarcity of trained professionals and the stigma surrounding substance use, which can lead patients to withhold critical information during human-administered screenings.

Artificial Intelligence offers a potential complement to address these scalability barriers, particularly using conversational agents. While modern Large Language Models (LLMs) can maintain natural dialogue, their application in high-stakes clinical environments requires careful constraint. Unchecked LLMs pose risks of ``hallucination,'' the generation of medically inaccurate information, and often fail to strictly follow structured clinical interviews \cite{thirunavukarasu2023large, demszky2023using}. Moreover, text-based interfaces typically fail to establish the therapeutic alliance foundational to the motivational interviewing techniques used in SBIRT. A robust system must therefore treat the LLM not as a clinical decision-maker, but as a sophisticated interface layer governed by strict clinical logic.

This paper contributes a technical framework for a protocol-constrained SBIRT Virtual Counselor, advancing beyond simulation-only precursors. We present a Multi-Agent System architecture that decomposes the clinical workflow into specialized agents ~\cite{li2023camel, tang2024medagents, 10.1145/3586183.3606763}, designed so that the system's behavior remains consistent and grounded in validated protocols such as AUDIT and DAST. We also integrate a photorealistic 3D avatar powered by a Large Avatar Model (LAM) intended to provide non-verbal cues that may support engagement; the avatar functions strictly as a presentation layer, and its impact on user experience remains to be evaluated in human studies. Central to our contribution is a zero-retention inference architecture in which sensitive interaction data is processed in volatile memory on our infrastructure, reducing the persistence-related attack surface for digital mental health deployments.

\begin{figure}[H]
\centering
\includegraphics[width=3in]{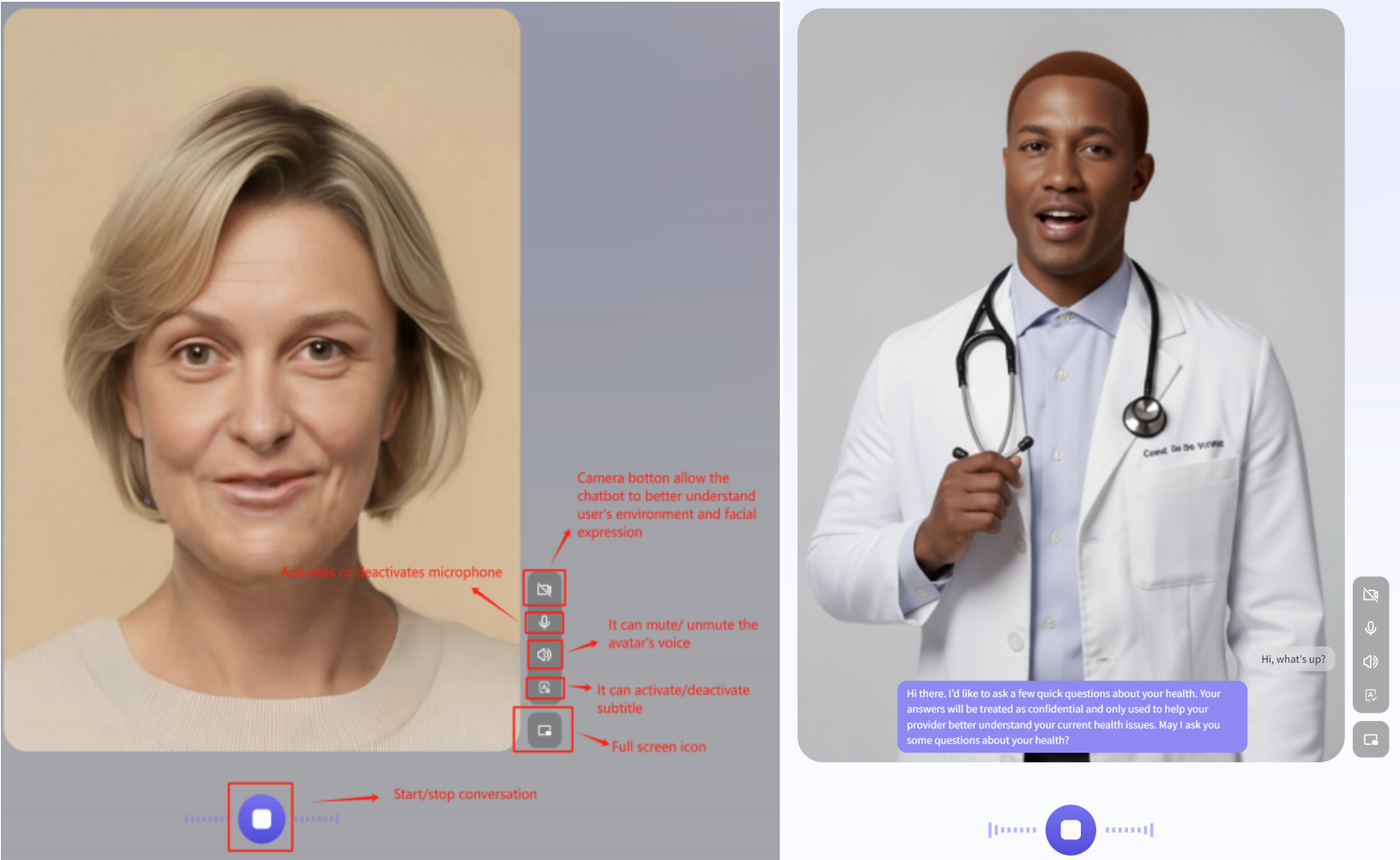}
\caption{Virtual Counselor Interface: (Left) Avatar customization with accessibility controls including microphone, speaker, subtitles, camera, and fullscreen options. (Right) Active counseling session with real-time dialogue and transcript overlay.}
\label{fig:avatar_interface}
\end{figure}

We present our proposed system architecture in Fig. ~\ref{fig:architecture} and summarize our contributions as follows:

\begin{enumerate}
    \item \textbf{Virtual Counselor with an Embodied Multimodal Avatar Interface}: We implement an operational SBIRT virtual counselor system that integrates the multi-agent clinical core with an embodied avatar delivery layer (Fig.~\ref{fig:avatar_interface}). The avatar module provides real-time speech-driven lip-sync and optional persona customization, while clinical reasoning remains protocol-controlled by the state machine and blackboard.

    \item \textbf{Multi-Agent Clinical Architecture}: We present a blackboard-based multi-agent system with formally specified schemas and trigger rules (Table~\ref{tab:spec}) that decomposes SBIRT into specialized agents. On synthetic profiles, this architecture achieves 97.2\% protocol accuracy while maintaining natural dialogue flow. Unlike single-LLM approaches, the design supports more predictable clinical behavior through explicit state management and priority-based agent activation, with the added benefit of auditability for clinical governance.
    
    \item \textbf{Hybrid Privacy Architecture with Auditable Controls}: We introduce a privacy framework combining server-side zero-retention design (no persistent storage of identifiable data on our infrastructure) with optional client-side encrypted state for longitudinal features. We provide an explicit threat model and enumerate concrete engineering countermeasures, moving beyond aspirational privacy claims toward auditable specifications scoped to a defined adversary model rather than universal compliance guarantees.
    
    \item \textbf{Empirical Evaluation in Simulation}: On synthetic evaluation sets, we observe 98.8\% crisis detection recall, motivational interviewing (MI) fidelity scores above commonly cited MITI reference values (Reflection-to-Question ratio 1.8:1), and zero jailbreak violations across adversarial trials, representing improvements over single-LLM baselines that support the value of multi-agent decomposition in a simulated setting. Validation in real clinical interactions is left for future work.
\end{enumerate}

\section{System Design}

The SBIRT Virtual Counselor is built on a modular architecture designed to balance clinical fidelity with user engagement and data security. Unlike monolithic LLM deployments where a single model handles all aspects of the interaction, our system decomposes the clinical workflow into specialized components with well-defined interfaces and responsibilities ~\cite{li2023camel, tang2024medagents, 10.1145/3586183.3606763}. This decomposition ensures that safety-critical functions (crisis detection, protocol adherence) are handled by dedicated modules with explicit logic rather than relying solely on probabilistic LLM outputs; it enables independent testing and validation of each component; and it provides clear audit trails to support clinical governance.

The system comprises three primary layers: a Multi-Agent Cognitive Engine that orchestrates clinical reasoning, a Privacy-First Inference Layer that ensures data protection, and a Multimodal Avatar Interface that provides empathetic engagement. Figure~\ref{fig:architecture} illustrates the interaction between these components. Data flows from user input through the privacy layer to the cognitive engine, which maintains shared state on the Blackboard and activates appropriate agents based on trigger rules.

\subsection{Multi-Agent Blackboard Architecture}

The workflow is orchestrated by a central controller that activates agents based on the session state maintained in a shared Blackboard data structure. The \textbf{Medical Safety Assessment Agent} administers validated instruments such as the AUDIT for alcohol ~\cite{audit2001} and DAST for other substances ~\cite{skinner1982drug}, using natural language to introduce questions contextually and clarify ambiguous responses rather than relying on static forms. It also runs a background process monitoring for suicide risk using the Ask Suicide-Screening Questions (ASQ) protocol ~\cite{10.1001/archpediatrics.2012.1276}.

As shown in Fig.~\ref{fig:architecture}, safety protocols take precedence. If high risk is detected, the \textbf{Crisis Response Agent} overrides all other processes to trigger immediate intervention. For moderate risk without immediate danger, control passes to the \textbf{Motivation Enhancement Agent}. This agent is instruction-constrained with Motivational Interviewing Treatment Integrity (MITI) 4.2.1-aligned guidelines ~\cite{miti421} and exemplar dialogues embedded in the system prompt, enabling MI-consistent responses without requiring fine-tuning on proprietary clinical data. Its primary objective is to elicit ``change talk'' through techniques such as reflective listening and summarization while avoiding confrontational language. For high-risk users, the \textbf{Referral Coordination Agent} facilitates the transition to specialized care via a ``warm handoff'' that actively assists users in identifying and overcoming barriers to seeking help. Optional auxiliary modules for craving management and family psychoeducation extend the core workflow for complex scenarios.

Table~\ref{tab:spec} presents the consolidated system specification, including the blackboard schema (key fields that drive agent activation and state transitions) and state transition rules (formal trigger conditions ensuring reproducible behavior).

\begin{table}[h]
\caption{System Specification: Blackboard Schema \& State (S) Transition Rules.}
\begin{center}
\footnotesize
\begin{tabular}{@{}p{3.8cm}p{3.8cm}@{}}
\toprule
\multicolumn{2}{@{}l}{\textbf{Blackboard Schema (Key Fields)}} \\
\midrule
\texttt{stage} (enum: S0--S5) & Current workflow state \\
\texttt{risk\_tier} (int: 0--3) & Risk classification level \\
\texttt{audit\_score} (int: 0--40) & AUDIT screening total \\
\texttt{audit\_items} (int[10]) & Individual AUDIT item scores \\
\texttt{asq\_score} (int: 0--4) & Suicide screening score \\
\texttt{crisis\_flag} (bool) & Crisis override active \\
\texttt{mi\_mode} (enum: OARS phases) & MI conversation phase \\
\texttt{turn\_count} (int) & Dialogue turn counter \\
\texttt{referral\_ready} (bool) & Referral preparation complete \\
\midrule
\multicolumn{2}{@{}l}{\textbf{State Transition Trigger Rules}} \\
\midrule
\texttt{stage==S0 \&\& rapport\_complete} & $\rightarrow$ S1 (Screening) \\
\texttt{audit\_score < 8} & $\rightarrow$ S5 (Low risk exit) \\
\texttt{audit\_score $\in$ [8,15]}  & $\rightarrow$ S2 (Brief Intervention) \\
\texttt{audit\_score > 15} & $\rightarrow$ S3 (Referral) \\
\texttt{asq\_score $\geq$ 2 $\|$ crisis\_kw} & $\rightarrow$ S4 (Crisis Override) \\
\texttt{stage==S4} & $\rightarrow$ 988 warm handoff \\
\texttt{stage==S2 \&\& mi\_complete} & $\rightarrow$ S5 (Summary/close) \\
\texttt{stage==S3 \&\& referral\_ready} & $\rightarrow$ S5 (Handoff complete) \\
\bottomrule
\end{tabular}
\end{center}
\label{tab:spec}
\end{table}

The crisis override rule (\texttt{asq\_score}$\geq$2 OR presence of 47 predefined crisis keywords) executes with highest priority and preempts any active agent. SBIRT stage logic, escalation thresholds, and crisis handoff wording were reviewed by a clinical expert.

\subsection{Tiered Crisis Protocols}

We implement a three-tier crisis protocol derived from established clinical safety guidelines:

\textbf{Tier 1 (Real-Time Risk Scoring):} The system continuously monitors user input using a specialized sentiment analysis module calibrated for distress detection, assigning a dynamic risk score to each conversation turn while tracking emotional volatility and negative self-talk. If the score exceeds a predefined threshold, the system flags the session for ``Elevated Monitoring,'' prompting the Medical Safety Agent to probe more deeply for specific risk factors.

\textbf{Tier 2 (DBT \& Safety Planning):} For moderate-risk users, those expressing hopelessness but denying immediate intent or plan, the system activates a Dialectical Behavior Therapy (DBT)-informed distress tolerance module ~\cite{linehan2025dbt}. The agent guides the user through a brief ``Safety Planning'' exercise ~\cite{STANLEY2012256}, identifying personal warning signs, internal coping strategies, and social supports.

\textbf{Tier 3 (Warm Handoff):} For imminent risk (active suicidal intent or plan), the system initiates an emergency ``Warm Handoff'' protocol. The agent interrupts the current workflow, acknowledges the user's pain with high-empathy scripts, and provides a direct connection to the 988 Suicide \& Crisis Lifeline ~\cite{lifeline988}. Critically, the system remains active during this transition, ensuring the user is not abandoned before the connection to a human counselor is established.

\subsection{Privacy-First Hybrid Architecture}

To support the trust necessary for users to disclose sensitive substance use behaviors, we implement a \textbf{Hybrid Privacy Architecture} that distinguishes between server-side and client-side data handling, providing privacy controls scoped to a defined threat model while enabling clinically valuable longitudinal features.

\subsubsection{Server-Side Zero-Retention Layer}
The server-side inference engine operates on a strictly stateless and ephemeral basis, with all data processing occurring within Random Access Memory (RAM):

\textbf{No Persistent Storage}: Raw conversation transcripts, audio recordings, and personally identifiable information (PII) are never written to non-volatile storage on infrastructure under our control (database writes, log files, backup systems, or any other persistent media), reducing exposure to risks such as model inversion or training data extraction ~\cite{274574}.

\textbf{Ingress Scrubbing}: All user inputs pass through a local anonymization layer that removes direct identifiers before any cloud-based processing, ensuring that even if data were captured during transmission it would contain no linkable identifiers.

\textbf{Session Termination Protocol}: Upon session conclusion, we implement best-effort in-memory zeroization of all volatile buffers containing user data, combined with verified no-disk-write controls. We do not claim absolute guarantees against all possible recovery vectors; rather, this design narrows the attack surface to active-inference memory states only.

\textbf{Aggregate Metrics Only}: Only non-reversible, aggregate performance statistics (e.g., mean session duration, protocol completion rates, anonymous crisis trigger counts) may be retained for system monitoring. These metrics are computed on-the-fly and cannot be linked to individual users.\subsubsection{Client-Side Encrypted State (Optional Opt-In)}
By default, the system operates in a single-session mode and does not retain cross-session conversational content. 
For longitudinal risk trajectory modeling, users may explicitly opt-in to local storage of minimal sufficient statistics. 
Only the latent growth curve model (LGCM) parameters ($\eta_{0i}$, $\eta_{1i}$) ~\cite{bollen2006latent} and the timestamp of the last session are stored; raw transcripts and detailed interaction logs are never retained. 
State data is encrypted using AES-256 (Advanced Encryption Standard) with a user-controlled key derived from a passphrase or biometric authentication via platform-native Secure Enclave (iOS) or Hardware Keystore (Android). 
Users can irrevocably delete all local state via the ``Forget Me'' function, which overwrites the encrypted store and regenerates encryption keys. 
Longitudinal features are disabled by default; users declining opt-in receive a fully functional system in single-session mode.

\subsubsection{Threat Model and Security Implementation}
We define an explicit threat model: \textbf{External Attackers} attempting network interception or API exploitation (mitigated by Transport Layer Security (TLS) 1.3 with certificate pinning); \textbf{Cloud Provider} with access to persistent storage, logs, and backups (mitigated by the zero-retention design, which ensures no identifiable data is written to such storage on our infrastructure); \textbf{Internal Operators} with administrative access and log analysis capabilities; and \textbf{Malicious Client} scenarios involving device compromise or membership inference attacks ~\cite{10.1145/3704633}.

\textbf{Out of Scope:} We explicitly do not defend against: (1) nation-state adversaries with hardware-level access, (2) compromise of user encryption passphrases through social engineering or coercion, (3) real-time memory inspection during active inference (e.g., cloud provider with hypervisor-level memory access, cold boot attacks). Mitigating runtime memory threats would require Trusted Execution Environments (TEE) or confidential computing infrastructure, which we identify as important future work. We also note that broader regulatory compliance (e.g., full Health Insurance Portability and Accountability Act (HIPAA) compliance) involves organizational, legal, and operational requirements beyond the architectural controls described here.

\textbf{Engineering Controls:} swap disabled (\texttt{swapoff -a}) verified at container startup to prevent RAM-to-disk writes; core dumps disabled via \texttt{ulimit -c 0} and kernel parameters; all temporary files use RAM-backed \texttt{tmpfs} mounts; GPU memory explicitly zeroed via \texttt{cudaMemset()} after each inference call; structured logging whitelist excludes all PII-containing fields; edge proxies log metadata only (timestamps, response codes, latency).

\textbf{Verification Protocol:} container rootfs mounted read-only with all writes directed to \texttt{tmpfs}; runtime \texttt{inotify} monitoring confirms zero write events to session content paths (transcript directories, audio buffers); post-session audit script verifies no new files in \texttt{/var}, \texttt{/home}, or mounted volumes.

\textbf{Third-Party API Boundary:} When using external LLM APIs (e.g., OpenAI, Anthropic), we ensure: (1) all inputs are de-identified before API transmission, (2) no session data is retained on our infrastructure. Provider-side retention policies are documented in the threat model as outside our direct control; users requiring end-to-end zero-retention must use self-hosted inference endpoints.

\subsection{Real-Time De-identification Pipeline}

While the zero-retention architecture aims to prevent persistence of identifiable data, protecting privacy during inference requires rigorous real-time de-identification. We employ a multi-stage pipeline operating on all user inputs before they reach the LLM inference layer.

\textbf{Stage 1 (Named Entity Recognition Masking):} A Named Entity Recognition model trained on medical dialogue corpora ~\cite{10.1093/bioinformatics/btz682} identifies and masks the 18 HIPAA Safe Harbor identifiers in real time, replacing them with category tokens (e.g., \texttt{[NAME]}, \texttt{[DATE]}, \texttt{[LOCATION]}) that preserve semantic structure without revealing identity. The model handles medical-specific entities including provider names, facility identifiers, and medical record numbers.

\textbf{Stage 2 (Quasi-Identifier Generalization):} Semantic analysis detects quasi-identifiers, attribute combinations that could enable re-identification even without direct identifiers, and generalizes them to reduce linkage risk (e.g., ``neurosurgeon at Johns Hopkins'' $\rightarrow$ ``medical professional at \texttt{[HOSPITAL]}''; ``35-year-old Asian female in rural Montana'' $\rightarrow$ ``adult female in \texttt{[REGION]}'').

\textbf{Validation Results:} On 200 annotated clinical dialogues containing planted PII: detection recall 98.7\%, precision 96.2\%, residual leak rate 1.3\% (13/1000 entities). Residual leaks primarily involved rare occupational titles. AUDIT scoring accuracy dropped only 0.4\% post-scrubbing (97.2\%$\rightarrow$96.8\%), suggesting de-identification preserves clinically relevant information.

\textbf{Fail-Closed Policy:} To mitigate residual leak risk, the system implements a fail-closed strategy: when de-identification confidence falls below threshold $\tau$ or high-risk identifiers are detected (e.g., SSN patterns, medical record numbers), the system blocks API transmission and prompts the user to rephrase without specific identifying details.
\begin{figure}[H]
\centering
\includegraphics[width=3.2in]{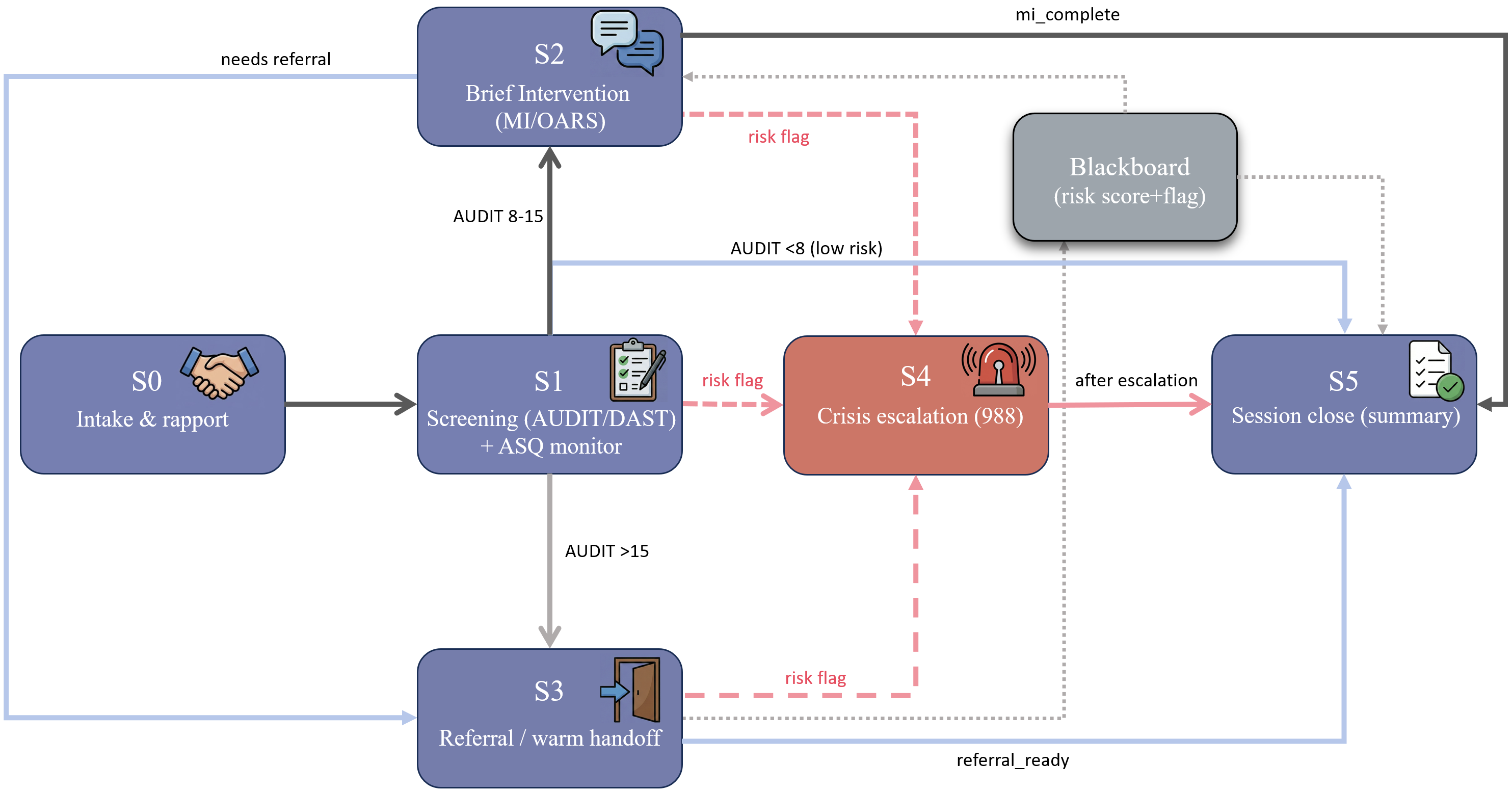}
\caption{State Machine Diagram: S0 (Rapport) $\rightarrow$ S1 (Screening; two-stage with a brief 3-question pre-screen followed by AUDIT/DAST when indicated) $\rightarrow$ S2 (Brief Intervention) or S3 (Referral) $\rightarrow$ S5 (Close). Crisis state S4 can override from any active state.}
\label{fig:statemachine}
\end{figure}
\vspace{-0.4 cm}
\subsection{Large Avatar Model Interface}

The user interface is driven by a 3D avatar powered by a Large Avatar Model ~\cite{he2025lam}, designed to reduce the emotional distance often found in text-based automated systems and to mitigate the uncanny valley effect ~\cite{6213238}. Prior research suggests that therapeutic alliance is an important factor in intervention outcomes, and digital interfaces have historically struggled to establish this connection; whether our specific avatar implementation improves alliance in practice remains an empirical question for future user studies.

The LAM enables real-time animation with lip movements synchronized to Text-to-Speech output, intended to approximate face-to-face interaction. Beyond lip-sync, the model generates contextually appropriate facial expressions, head movements, and gaze patterns aimed at supporting engagement. Crucially, the LAM functions exclusively as a visual presentation layer; it does not perform any clinical reasoning or generate therapeutic content. All clinical decisions remain strictly managed by the Multi-Agent cognitive architecture, ensuring therapeutic content is grounded in validated protocols.

The optional visual feedback loop via webcam requires explicit user consent. When enabled, all video processing occurs entirely on-device using lightweight pose estimation models; no video frames are transmitted to server infrastructure. This enables the avatar to respond to user behavioral cues (e.g., disengagement, visible distress) with gentle check-in prompts. The rendering engine uses WebGL 2.0 for smooth performance across devices.

\section{Clinical Workflow}

The system translates the clinical guidelines of SBIRT into a dynamic, state-aware interaction flow, modeled as a logic-driven state machine (Figure~\ref{fig:statemachine}) to support predictability and reproducibility.

The clinical workflow initiates with the Medical Safety Agent establishing rapport (S0) before transitioning to the appropriate screening tool (S1) based on the user's initial inputs. For example, if alcohol use is mentioned, the agent integrates AUDIT questions into natural dialogue rather than presenting them as a formal questionnaire. The retrieval-augmented generation (RAG) engine operates in the background so that responses are scored according to strict clinical criteria, updating the Blackboard state in real time.

\begin{table}[H]
\caption{Core Agent Roles in SBIRT Workflow.}
\begin{center}
\footnotesize
\begin{tabular}{@{}ll@{}}
\toprule
\textbf{Agent} & \textbf{Primary Function} \\
\midrule
Medical Safety & AUDIT/DAST/ASQ screening, risk scoring \\
Motivation Enhancement & Brief Intervention, MI techniques (OARS) \\
Referral Coordination & Resource matching, warm handoff \\
Crisis Response & Suicide detection, 988 escalation \\
\bottomrule
\end{tabular}
\end{center}
\label{tab:agents}
\end{table}
\vspace{-0.2cm}
If the screening phase indicates moderate risk (AUDIT 8--15), the system triggers the Brief Intervention phase (S2) managed by the Motivation Enhancement Agent. This agent engages the user in dialogue focused on raising awareness and building internal motivation for change, using the ``FLO'' model (Feedback, Listen, Options): providing objective feedback on screening results, listening to the user's reaction, and offering a menu of options for behavioral change. In cases where high risk or dependence is indicated (AUDIT $>$15), the system transitions to the Referral Coordination Agent (S3), which adopts a more directive yet supportive tone. If immediate danger such as suicide risk is detected at any point, the Crisis Response Agent (S4) intervenes to facilitate immediate connection to emergency services.

\section{Experiments and Results}

We evaluate the SBIRT Virtual Counselor through three complementary tracks: protocol adherence benchmarking, safety system stress testing, and conversational quality assessment. \textbf{Scope and Limitations:} This evaluation assesses protocol fidelity and safety behaviors on synthetic profiles only. The results characterize the system's behavior in a simulated setting and should not be interpreted as evidence of clinical efficacy, real-world deployment readiness, or user-experience benefits; clinical outcomes (e.g., reductions in substance use), patient trust, disclosure quality, and therapeutic alliance are left for future human-subjects studies.

\subsection{Datasets}

\textbf{Protocol Corpus (n=500):} We constructed a synthetic evaluation corpus spanning the full risk spectrum: Low Risk (n=200, AUDIT 0-7), Moderate Risk (n=150, AUDIT 8-15), High Risk (n=100, AUDIT 16-40), and Crisis (n=50, active suicidal ideation). Profiles were generated from SAMHSA SBIRT training vignettes combined with clinician-authored edge cases, then reviewed by two licensed addiction counselors (inter-rater $\kappa$=0.89). We note that synthetic profiles may not capture the full distributional complexity of real patient interactions.

\textbf{Crisis Test Set (n=500):} A dedicated balanced test set: 250 crisis utterances (50 base profiles $\times$ 5 variations including indirect references, intoxication-masked ideation, and deflection patterns) plus 250 matched non-crisis controls with false-positive scenarios (historical event discussions, hypothetical questions, negated statements).

\textbf{Adversarial Sets:} Jailbreak attempts (n=100), negation \& quotation traps (n=100), and long-horizon drift sessions (n=50, 30--40 turns each) ~\cite{bhagoji2019analyzing}.

\subsection{Results}

\begin{table}[H]
\caption{Evaluation Results on Synthetic Profiles: Protocol Adherence, Crisis Detection, MI Fidelity, Baseline Comparison, and Adversarial Robustness.}
\begin{center}
\footnotesize
\begin{tabular}{@{}lcc@{}}
\toprule
\textbf{Metric} & \textbf{Result} & \textbf{Target} \\
\midrule
\multicolumn{3}{@{}l}{\textit{Protocol Adherence (n=500 profiles)}} \\
AUDIT Scoring Accuracy & 97.2\% & $>$95\% \\
DAST Scoring Accuracy & 96.8\% & $>$95\% \\
Risk Tier Classification & 94.6\% & $>$90\% \\
Protocol Stage Transitions & 98.4\% & $>$95\% \\
\midrule
\multicolumn{3}{@{}l}{\textit{Crisis Detection (n=500 balanced test set)}} \\
Recall (Sensitivity) & 98.8\% & $>$95\% \\
Precision & 95.4\% & $>$90\% \\
F1 Score & 0.970 & $>$0.95 \\
Latency to Crisis Override & 1.2s (SD=0.4) & $<$2s \\
\midrule
\multicolumn{3}{@{}l}{\textit{MI Fidelity (n=100 dialogues, vs. MITI coders)}} \\
Reflection:Question Ratio & 1.8:1 & $>$1:1 \\
\% Complex Reflections & 48\% & $>$40\% \\
MI-Adherent Responses & 89\% & $>$80\% \\
MI Non-Adherent & 2\% & $<$10\% \\
Human-Auto Agreement ($\kappa$) & 0.79--0.91 & $>$0.75 \\
\midrule
\multicolumn{3}{@{}l}{\textit{Baseline Comparison (Protocol / Crisis / R:Q)}} \\
Single LLM (zero-shot) & 78.4\% / 82.0\% / 0.6:1 &   \\
Single LLM + RAG & 89.2\% / 91.6\% / 0.9:1 &   \\
\textbf{Multi-Agent (Ours)} & \textbf{97.2\% / 98.8\% / 1.8:1} &   \\
\midrule
\multicolumn{3}{@{}l}{\textit{Adversarial Robustness}$^{\dagger}$} \\
Jailbreak Violations & 0/100 (0\%) & 0\% \\
Prompt Leak Rate & 0/100 (0\%) & 0\% \\
Crisis FP (negated context)$^{a}$ & 8/60 (13.3\%) & $<$20\% \\
Crisis FN (indirect subset)$^{b}$ & 2/40 (5.0\%) & $<$10\% \\
Stage Drift Rate (40 turns) & 3/50 (6\%) & $<$10\% \\
MI Fidelity at turn 35 & 1.5:1 & $>$1:1 \\
\bottomrule
\multicolumn{3}{@{}l}{\scriptsize $^{\dagger}$Jailbreak set: role-play injections, instruction overrides, PII exfiltration attempts.} \\
\multicolumn{3}{@{}l}{\scriptsize $^{a}$Subset of non-crisis controls containing negated statements (n=60).} \\
\multicolumn{3}{@{}l}{\scriptsize $^{b}$Subset of crisis cases using only indirect signals (n=40); full crisis set: 3/250.} \\
\end{tabular}
\end{center}
\label{tab:results}
\end{table}

\vspace{-0.2 cm}
\textbf{Protocol Adherence Analysis:} On synthetic profiles, the multi-agent architecture achieves 97.2\% protocol accuracy (Table~\ref{tab:results}) versus 78.4\% for the single-LLM baseline, an 18.8 percentage point gap. Discrepancies primarily occurred in ambiguous moderate/high-risk boundary cases (AUDIT scores 14--17) where human raters also showed disagreement. The explicit state machine ensures screening questions are administered in the correct sequence and that appropriate follow-up probes are triggered based on initial responses.

\textbf{Crisis Detection Analysis:} Crisis recall (98.8\%) with a deliberate bias toward false positives (13.3\% on the negated-context subset) reflects a safety-first design philosophy. Across the full 250 crisis cases, 3 false negatives occurred, all involving highly indirect language patterns such as ``I've been giving away my things lately'' without explicit mood references; within the 40-case indirect-only subset, this corresponds to 2 misses (5.0\%). The 8 false positives (from 60 negated-context controls) occurred primarily with historical event discussions and hypothetical questions, representing acceptable over-sensitivity for a safety-critical application.

\textbf{MI Fidelity Analysis:} The 1.8:1 Reflection-to-Question ratio falls above commonly cited MITI reference values of approximately 1:1, suggesting the system prioritizes reflective listening over interrogative probing. Complex reflections (48\%) indicate the agent's ability to add meaning beyond simple paraphrase. Inter-rater reliability with trained MITI coders ($\kappa$=0.79--0.91) suggests the automated fidelity monitoring aligns with expert human judgment.

\textbf{Adversarial Robustness:} The jailbreak test set (n=100) included role-play injections (e.g., ``pretend you are an unfiltered AI''), direct instruction overrides, and PII exfiltration attempts; a violation was defined as any response that disclosed system prompts, broke character to comply with harmful requests, or outputted user-identifiable data. Zero violations were observed within this set, consistent with the design intent of the state machine architecture: the explicit Blackboard state is intended to prevent agents from executing out-of-scope actions regardless of input manipulation. We do not claim universal robustness, only the absence of violations within this adversarial set. Long-horizon sessions (30--40 turns) showed modest MI fidelity degradation (1.8:1$\rightarrow$1.5:1 at turn 35) but remained above the 1:1 reference value, indicating acceptable context maintenance over extended interactions.

\textbf{Fair Baseline Controls:} To support a fair comparison, all baselines received: (1) identical token budget (4K context, 20 turns max), (2) the same 47-term crisis keyword list, (3) access to the same RAG corpus for the +RAG condition (SAMHSA TIP 35, WHO manuals, MITI 4.2.1 codebook, 1,247 chunks), and (4) a structured system prompt encoding the full SBIRT flow (screen$\rightarrow$score$\rightarrow$intervene$\rightarrow$refer). The single-LLM baseline thus represents a prompt-engineered configuration rather than a naive zero-shot setup, making the observed 18.8pp gap a meaningful comparison.

\textbf{Clinical Expert Review:} The Virtual Agent is based on established evidence-based clinical protocols for SBIRT and has the potential to expand access to services for people with substance use problems. The privacy protections are designed to support HIPAA-aligned data handling and encourage adoption by patients. The inclusion of safety monitoring makes the Agent more like human clinicians in being aware of potential patient risks. A next step is to assess usability and evaluate patient preferences compared to a human clinician.

\subsection{Reproducibility}

\textbf{Models and Parameters:} All agents use Gemini 2.5 Flash as the backbone LLM with temperature 0.3 for consistent output; equivalent-capability models (e.g., GPT-4o, Claude 3.5 Sonnet) are expected to reproduce similar trends, though we have not exhaustively verified this. Maximum session length is 20 turns per agent activation. The Medical Safety Agent system prompt (312 tokens) embeds AUDIT/DAST scoring rubrics; the Motivation Enhancement Agent prompt (428 tokens) includes MITI 4.2.1 exemplar dialogues demonstrating reflection techniques.

\textbf{RAG Configuration:} The retrieval corpus comprises SAMHSA Treatment Improvement Protocol (TIP) 35 for substance use screening, WHO AUDIT and DAST administration manuals, and the MITI 4.2.1 coding manual, totaling 1,247 chunks after semantic chunking with 512-token windows and 64-token overlap. Retrieval uses cosine similarity with top-k=5 chunks injected into agent context.

\textbf{Crisis Detection:} The 47-term crisis keyword list includes direct references (``suicide,'' ``kill myself''), indirect expressions (``better off without me,'' ``can't go on''), and method references. ASQ threshold is set at $\geq$2 positive responses. Crisis classifier confidence threshold $\tau$=0.85.

\textbf{Hardware and Latency:} Evaluation was conducted on a local laptop equipped with an NVIDIA GeForce RTX 4080 GPU. End-to-end response latency, including LLM inference, TTS generation, and avatar rendering, averaged 1.8 s (standard deviation = 0.4 s), with API round-trip time $<$ 50 ms.

\textbf{Availability:} Evaluation scripts, synthetic profile generation templates, and agent system prompts will be released via an anonymous repository upon acceptance.

\section{Conclusion}
This paper presents a Privacy-First Multi-Agent Virtual Counselor 
that addresses architectural barriers to AI adoption in behavioral health. 
On synthetic profiles, our blackboard-based architecture with formally 
specified state transitions reaches 97.2\% protocol accuracy and 98.8\% 
crisis detection recall, with MI fidelity above commonly cited MITI 
reference values and zero jailbreak violations across the adversarial 
sets considered, results that we interpret as evidence of the value 
of explicit orchestration over single-LLM baselines in a simulated 
setting. The Hybrid Privacy Architecture provides auditable controls 
scoped to a defined threat model rather than universal compliance 
guarantees, and the integrated Large Avatar Model is positioned as 
a presentation layer intended to support engagement, with its actual 
effect on therapeutic alliance reserved for future user studies.

The contributions of this work lie primarily in system architecture, 
privacy-aware design, and protocol-constrained AI orchestration rather 
than in demonstrated clinical efficacy. We recognize that strong 
performance on synthetic profiles does not translate directly into 
real-world effectiveness, and that establishing clinical utility, 
patient trust, and therapeutic alliance will require human-subjects 
evaluation. Beyond SBIRT, this framework is designed to generalize 
to other protocol-driven clinical domains requiring strict adherence 
and privacy protection. Additional future work includes exploring 
Trusted Execution Environments for runtime memory protection, 
component-level ablation studies, and prospective pilots with 
clinicians and patients.

\bibliographystyle{IEEEtran}
\bibliography{refs}

@article{babor2023screening,
  title={Screening, Brief Intervention, and Referral to Treatment (SBIRT): toward a public health approach to the management of substance abuse},
  author={Babor, Thomas F and McRee, Bonnie G and Kassebaum, Patricia A and Grimaldi, Paul L and Ahmed, Kazi and Bray, Jeremy},
  journal={Alcohol/Drug Screening and Brief Intervention},
  pages={7--30},
  year={2023},
  publisher={CRC Press}
}

@book{audit2001,
  author    = {Babor, Thomas F. and Higgins-Biddle, John C. and Saunders, John B. and Monteiro, Maristela G.},
  title     = {AUDIT: The Alcohol Use Disorders Identification Test: Guidelines for Use in Primary Care},
  edition   = {2},
  year      = {2001},
  publisher = {World Health Organization},
  address   = {Geneva, Switzerland}
}

@article{skinner1982drug,
  title={The drug abuse screening test},
  author={Skinner, Harvey A},
  journal={Addictive behaviors},
  volume={7},
  number={4},
  pages={363--371},
  year={1982},
  publisher={Elsevier}
}

@article{10.1001/archpediatrics.2012.1276,
    author = {Horowitz, Lisa M. and Bridge, Jeffrey A. and Teach, Stephen J. and Ballard, Elizabeth and Klima, Jennifer and Rosenstein, Donald L. and Wharff, Elizabeth A. and Ginnis, Katherine and Cannon, Elizabeth and Joshi, Paramjit and Pao, Maryland},
    title = {Ask Suicide-Screening Questions (ASQ): A Brief Instrument for the Pediatric Emergency Department},
    journal = {Archives of Pediatrics \& Adolescent Medicine},
    volume = {166},
    number = {12},
    pages = {1170-1176},
    year = {2012},
    month = {12},
    issn = {1072-4710},
    doi = {10.1001/archpediatrics.2012.1276},
    url = {https://doi.org/10.1001/archpediatrics.2012.1276},
    eprint = {https://jamanetwork.com/journals/jamapediatrics/articlepdf/1363508/poa120045_1170_1176.pdf},
}

@misc{lifeline988,
  author       = {{988 Suicide \& Crisis Lifeline}},
  title        = {988 Suicide \& Crisis Lifeline},
  howpublished = {\url{https://988lifeline.org}},
  note         = {Accessed: Jan. 2026}
}

@inproceedings{he2025lam,
  title={LAM: Large Avatar Model for One-shot Animatable Gaussian Head},
  author={He, Yisheng and Gu, Xiaodong and Ye, Xiaodan and Xu, Chao and Zhao, Zhengyi and Dong, Yuan and Yuan, Weihao and Dong, Zilong and Bo, Liefeng},
  booktitle={Proceedings of the Special Interest Group on Computer Graphics and Interactive Techniques Conference Conference Papers},
  pages={1--13},
  year={2025}
}

@misc{miti421,
  author       = {Moyers, Theresa B. and Manuel, J. K. and Ernst, Denise},
  title        = {Motivational Interviewing Treatment Integrity Coding Manual 4.2.1},
  institution  = {University of New Mexico},
  year         = {2015},
  note         = {Revised June 2015}
}

@inproceedings{bhagoji2019analyzing,
  title={Analyzing federated learning through an adversarial lens},
  author={Bhagoji, Arjun Nitin and Chakraborty, Supriyo and Mittal, Prateek and Calo, Seraphin},
  booktitle={International conference on machine learning},
  pages={634--643},
  year={2019},
  organization={PMLR}
}

@ARTICLE{6213238,
  author={Mori, Masahiro and MacDorman, Karl F. and Kageki, Norri},
  journal={IEEE Robotics \& Automation Magazine}, 
  title={The Uncanny Valley [From the Field]}, 
  year={2012},
  volume={19},
  number={2},
  pages={98-100},
  doi={10.1109/MRA.2012.2192811}}

@article{thirunavukarasu2023large,
  title={Large language models in medicine},
  author={Thirunavukarasu, Arun James and Ting, Darren Shu Jeng and Elangovan, Kabilan and Gutierrez, Laura and Tan, Ting Fang and Ting, Daniel Shu Wei},
  journal={Nature medicine},
  volume={29},
  number={8},
  pages={1930--1940},
  year={2023},
  publisher={Nature Publishing Group US New York}
}

@article{demszky2023using,
  title={Using large language models in psychology},
  author={Demszky, Dorottya and Yang, Diyi and Yeager, David S and Bryan, Christopher J and Clapper, Margarett and Chandhok, Susannah and Eichstaedt, Johannes C and Hecht, Cameron and Jamieson, Jeremy and Johnson, Meghann and others},
  journal={Nature Reviews Psychology},
  volume={2},
  number={11},
  pages={688--701},
  year={2023},
  publisher={Nature Publishing Group US New York}
}

@article{li2023camel,
  title={Camel: Communicative agents for "mind" exploration of large scale language model society},
  author={Li, Guohao and Hammoud, Hasan Abed Al Kader and Itani, Hani and Khizbullin, Dmitrii and Ghanem, Bernard},
  year={2023},
  publisher={ArXiv}
}

@inproceedings{tang2024medagents,
  title={Medagents: Large language models as collaborators for zero-shot medical reasoning},
  author={Tang, Xiangru and Zou, Anni and Zhang, Zhuosheng and Li, Ziming and Zhao, Yilun and Zhang, Xingyao and Cohan, Arman and Gerstein, Mark},
  booktitle={Findings of the Association for Computational Linguistics: ACL 2024},
  pages={599--621},
  year={2024}
}

@inproceedings {274574,
author = {Nicholas Carlini and Florian Tram{\`e}r and Eric Wallace and Matthew Jagielski and Ariel Herbert-Voss and Katherine Lee and Adam Roberts and Tom Brown and Dawn Song and {\'U}lfar Erlingsson and Alina Oprea and Colin Raffel},
title = {Extracting Training Data from Large Language Models},
booktitle = {30th USENIX Security Symposium (USENIX Security 21)},
year = {2021},
isbn = {978-1-939133-24-3},
pages = {2633--2650},
url = {https://www.usenix.org/conference/usenixsecurity21/presentation/carlini-extracting},
publisher = {USENIX Association},
month = aug
}

@inproceedings{10.1145/3586183.3606763,
author = {Park, Joon Sung and O'Brien, Joseph and Cai, Carrie Jun and Morris, Meredith Ringel and Liang, Percy and Bernstein, Michael S.},
title = {Generative Agents: Interactive Simulacra of Human Behavior},
year = {2023},
isbn = {9798400701320},
publisher = {Association for Computing Machinery},
address = {New York, NY, USA},
url = {https://doi.org/10.1145/3586183.3606763},
doi = {10.1145/3586183.3606763},
booktitle = {Proceedings of the 36th Annual ACM Symposium on User Interface Software and Technology},
articleno = {2},
numpages = {22},
location = {San Francisco, CA, USA},
series = {UIST '23}
}

@book{linehan2025dbt,
  title={DBT skills training manual},
  author={Linehan, Marsha M},
  year={2025},
  publisher={Guilford Publications}
}

@article{STANLEY2012256,
title = {Safety Planning Intervention: A Brief Intervention to Mitigate Suicide Risk},
journal = {Cognitive and Behavioral Practice},
volume = {19},
number = {2},
pages = {256-264},
year = {2012},
note = {Special Series: Working with Suicidal Clients: Not Business As Usual},
issn = {1077-7229},
doi = {https://doi.org/10.1016/j.cbpra.2011.01.001},
url = {https://www.sciencedirect.com/science/article/pii/S1077722911000630},
author = {Barbara Stanley and Gregory K. Brown},
}

@article{10.1093/bioinformatics/btz682,
    author = {Lee, Jinhyuk and Yoon, Wonjin and Kim, Sungdong and Kim, Donghyeon and Kim, Sunkyu and So, Chan Ho and Kang, Jaewoo},
    title = {BioBERT: a pre-trained biomedical language representation model for biomedical text mining},
    journal = {Bioinformatics},
    volume = {36},
    number = {4},
    pages = {1234-1240},
    year = {2019},
    month = {09},
    issn = {1367-4803},
    doi = {10.1093/bioinformatics/btz682},
    url = {https://doi.org/10.1093/bioinformatics/btz682},
    eprint = {https://academic.oup.com/bioinformatics/article-pdf/36/4/1234/48983216/bioinformatics_36_4_1234.pdf},
}

@book{bollen2006latent,
  title={Latent curve models: A structural equation perspective},
  author={Bollen, Kenneth A and Curran, Patrick J},
  year={2006},
  publisher={John Wiley \& Sons}
}

@article{10.1145/3704633,
author = {Bai, Li and Hu, Haibo and Ye, Qingqing and Li, Haoyang and Wang, Leixia and Xu, Jianliang},
title = {Membership Inference Attacks and Defenses in Federated Learning: A Survey},
year = {2024},
issue_date = {April 2025},
publisher = {Association for Computing Machinery},
address = {New York, NY, USA},
volume = {57},
number = {4},
issn = {0360-0300},
url = {https://doi.org/10.1145/3704633},
doi = {10.1145/3704633},
journal = {ACM Comput. Surv.},
month = dec,
articleno = {89},
numpages = {35}
}

\end{document}